\documentclass[11pt]{article}

\usepackage[preprint]{acl}

\usepackage{times}
\usepackage{latexsym}
\usepackage[T1]{fontenc}
\usepackage[utf8]{inputenc}
\usepackage{microtype}
\usepackage{inconsolata}
\usepackage{graphicx}
\usepackage{booktabs}
\usepackage{amsmath}
\usepackage{amssymb}
\usepackage{tabularx}
\usepackage{multirow}
\usepackage{xcolor}
\usepackage{xurl}
\usepackage{placeins}

\graphicspath{{./}}
\newcommand{\yes}{\textsc{yes}}
\newcommand{\no}{\textsc{no}}

\newenvironment{appendixtable}
  {\par\smallskip\noindent\begin{minipage}{\columnwidth}\captionsetup{type=table,hypcap=false}}
  {\end{minipage}\par\smallskip}

\title{Do Structured Rationale Prompts Improve Probability Estimates?\\A Retrospective Metaculus Study}

\author{Pareel Amre \quad Adam Jatowt \quad Michael F\"arber \quad Subhendu Khatuya}
\hypersetup{
  pdftitle={Do Structured Rationale Prompts Improve Probability Estimates? A Retrospective Metaculus Study},
  pdfauthor={Pareel Amre, Adam Jatowt, Michael F\"arber, Subhendu Khatuya}
}
\date{}

\begin{document}
\maketitle

\begin{abstract}
We test whether asking language models to structure their explanations improves the probabilities they report for binary events. We hold news evidence fixed across prompts on 1,580 resolved Metaculus questions. Some articles describe completed events, making this a retrospective evaluation. When three models report event probabilities directly on a stratified 100-question sample, paired Brier intervals for the 24 structured-prompt comparisons either include zero or favor the neutral prompt. On a shared 255-question panel, structured prompts lower Brier for a quantized Qwen2.5 model; its largest observed gain is concentrated in cases where the reported probability and answer disagree. Qwen3 thinking lowers Brier by .031 (95\% CI [.015,.047]) on valid pairs, and the gain persists when invalid responses are assigned a probability of .5. Higher GPT-OSS reasoning effort lowers Brier on valid pairs; its interval includes zero under the same fallback. Full-benchmark Brier rankings depend on how the recorded confidence field is interpreted. The neutral prompt has the highest pooled label accuracy at temperature zero (76.73\%).
\end{abstract}

\section{Introduction}

When a large language model (LLM) estimates an event probability, its prompt may also ask for an explanation, a judgment about source credibility, or a list of conditions for the event. These instructions can change both the explanation and the probability. We measure how much they change the quality of the reported probability when the model receives the same question and evidence.\footnote{Code, inputs, and results are available at \url{https://anonymous.4open.science/r/forecasting-review-materials-7bd29c4e3a81/README.md}.}

\begin{figure*}[t]
  \centering
  \includegraphics[width=.92\textwidth]{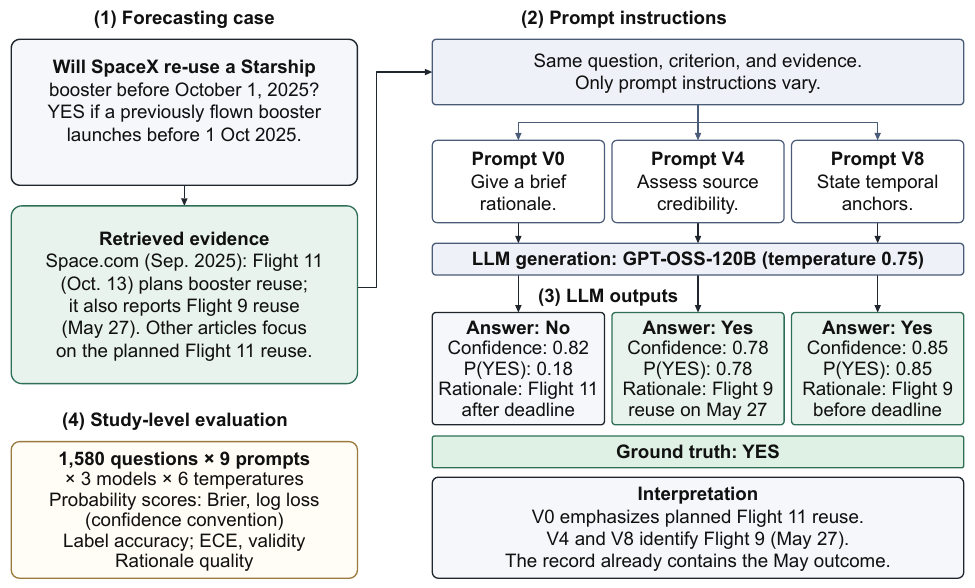}
  \caption{Metaculus question 29222, resolved \yes{} (GPT-OSS-120B, $T=.75$). Each prompt produces an answer, confidence, and rationale from identical inputs. The displayed probabilities use the selected-answer convention, so \texttt{No | .82} gives $P(\yes)=.18$. The diagram shows model outputs with shortened descriptions. A September article reports reuse completed on May 27.}
  \label{fig:rationale-intervention}
\end{figure*}

Probability quality matters when a decision depends on how likely an event is. Prices of binary contracts can reflect market-implied probabilities \citep{wolfers2006interpreting}. A model can answer \yes{} with either a .55 or a .95 probability of the event; both answers count equally toward accuracy. Brier score measures how close each probability is to the observed outcome. We use Brier score as the primary metric and evaluate categorical answers separately.

We use 1,580 resolved binary questions from Metaculus, a public forecasting platform whose questions specify how outcomes are determined \citep{metaculusfaq}. Each model sees archived evidence and returns an answer, a numeric estimate, and a rationale in a single response. A neutral prompt asks for a rationale without specifying its content. Eight alternatives ask for particular content, and six of those also add a field to the response. The comparison measures the effect of each complete prompt configuration. Some sources report the qualifying event itself, so the study measures retrospective probability estimation under the supplied evidence.

Figure~\ref{fig:rationale-intervention} shows how GPT-OSS answers whether SpaceX would reuse a Starship booster before October 1, 2025. The same September article reports a reuse completed in May and a flight planned for October \citep{wall2025starship}. The neutral prompt focuses on the later flight and answers \no{}. The credibility and temporal prompts identify the May reuse and answer \yes{}.

We ask three questions. First, how do prompt structure and reasoning settings affect Brier score when the model reports $P(\yes)$ directly? Second, how sensitive are full-benchmark Brier rankings to what the recorded confidence number means? Third, what changes when we score the emitted labels instead of the probabilities?

\section{Related Work}

\paragraph{LLM forecasting.}
Autocast uses date-indexed evidence \citep{zou2022forecasting}, and retrieval-augmented systems and ensembles approach human forecasting performance \citep{halawi2024approaching,schoenegger2024wisdom}. ForecastBench and FutureX evaluate systems on unresolved events \citep{karger2025forecastbench,zeng2026futurex}, while Forecast-Dojo pairs resolved markets with dated news \citep{ye2026forecastdojo}. Prompt comparisons generally find limited gains from additional structure \citep{schoenegger2025prompt,tabet2026when}. Holding the evidence fixed isolates the judgment stage of a system that would also need to find relevant information \citep{liptay2026strategic}.

\paragraph{Rationales and faithfulness.}
Chain-of-thought and self-consistency help some tasks \citep{wei2022chain,wang2023selfconsistency}. Explanation quality, faithfulness, and outcome accuracy are separate evaluation targets \citep{jacovi2020faithfully,wiegreffe2021teach,chi2026worldreasoner}. Formatting alone can change performance \citep{sclar2024formatting,tam2024freely}. We study single-response generation and use held-out recalibration as a separate comparator \citep{cruz2025improving}.

\paragraph{Probability and rationale evaluation.}
Brier is a proper scoring rule; ECE is a bin-dependent diagnostic \citep{brier1950verification,guo2017calibration,geng2024survey}. Verbalized confidence can be calibrated in some question-answering settings \citep{tian2023just}, but elicitation methods vary across tasks and models \citep{xiong2024uncertainty}. This motivates explicit probability instructions rather than inferring a referent from a field name. Fine-grained rationale attributes provide complementary diagnostics \citep{li2025rethinking}; judge biases motivate human checks \citep{liu2023geval,zheng2023judging,wang2024fair,stureborg2024inconsistent}.

\section{Study Design}
\label{sec:design}

\subsection{Task Definition}
\label{sec:task}

The model receives a binary question, its description and resolution criterion, and evidence from up to three news articles. It returns a JSON object with a \yes{} or \no{} answer, a number in $[0,1]$, and a rationale. We reserve the recorded outcome $y_i\in\{0,1\}$ for scoring, with 1 denoting \yes{}.

\paragraph{Confidence and event probability.}
The full-benchmark sweep uses prompts that specify a confidence field $c_i$ without defining what it refers to. Under the \emph{selected-answer} reading, $c_i$ is the probability of the emitted label $\hat{a}_i$:
\begin{equation}
p_i(\yes)=
\begin{cases}
c_i,& \hat{a}_i=\yes,\\
1-c_i,& \hat{a}_i=\no.
\end{cases}
\label{eq:probability}
\end{equation}
Under the other reading, the same field directly represents $P(\yes)$, so $p_i(\yes)=c_i$. The two readings agree for an emitted \yes{} and differ for an emitted \no{}. In the direct-probability experiments we specify the event probability explicitly, regardless of the emitted label.

\paragraph{Scoring.}
The Brier score is
\begin{equation}
\mathrm{BS}=\frac{1}{N}\sum_{i=1}^{N}(p_i-y_i)^2.
\end{equation}
Here $p_i$ denotes the probability of \yes{}. Lower Brier is better. If the event has probability $q$, the expected loss of reporting $p$ is $(p-q)^2+q(1-q)$, minimized at $p=q$ \citep{brier1950verification}. Accuracy uses the emitted answer, which may disagree with the label implied by thresholding $p_i$ at .5.

\subsection{Rationale Interventions}
\label{sec:interventions}

Table~\ref{tab:variants} defines the eight structured alternatives to the neutral prompt V0. All request a rationale. V4 and V7 keep the neutral output schema and modify the rationale instructions. Each of the other six changes both the instructions and the fields the model must return.

\begin{table}[t]
\centering
\small
\setlength{\tabcolsep}{3pt}
\begin{tabularx}{\columnwidth}{@{}llXc@{}}
\toprule
\textbf{Focus} & \textbf{ID} & \textbf{Rationale instruction} & \textbf{Field} \\
\midrule
Baseline & V0 & Neutral rationale & -- \\
\midrule
\multirow{4}{*}{Content}
  & V1 & Restate the predicted event & Yes \\
  & V2 & Identify the decisive attribute & Yes \\
  & V5 & List two to four key conditions & Yes \\
  & V8 & State relevant temporal anchors & Yes \\
\midrule
\multirow{3}{*}{Epistemic}
  & V3 & Declare the reasoning type & Yes \\
  & V4 & Assess source credibility/recency & No \\
  & V7 & Use explicit uncertainty language & No \\
\midrule
Procedural & V6 & Give two to three reasoning steps & Yes \\
\bottomrule
\end{tabularx}
\caption{Rationale instructions and whether each prompt adds a named output field to the neutral schema.}
\label{tab:variants}
\end{table}

Schemas list \texttt{predicted\_answer} and \texttt{confidence} before \texttt{rationale}, then any extra field. The saved main-study responses contain parsed fields, so they do not establish the order in which the model emitted them.

\section{Experimental Setup}
\label{sec:experimental_setup}

\subsection{Benchmark and Evidence}
\label{sec:benchmark}

The benchmark contains 1,580 binary questions with recorded resolution dates from February 1, 2025 to February 16, 2026. Of these, 556 resolve \yes{} and 1,024 resolve \no{}. Metaculus provides explicit criteria and recorded outcomes, and the stored evidence lets us hold the input fixed across prompt conditions.

\paragraph{Evidence.}
We retrieved articles through Google News and GDELT using queries derived from the questions. The archive contains 3,387 articles (mean 2.14 per question), and 96 questions have none. Alongside each article summary, the input includes a Forecasting-Ready Summary (FRS) with event attributes, dates, conditions, source credibility, modality, and an explanation of how the article bears on the question. These evidence annotations are fixed inputs prepared before generation. The model's rationale is part of its output.

\paragraph{Evidence timing.}
With timezone-free timestamps interpreted as UTC, all 3,379 dated articles precede recorded resolution. Eight articles are undated. The recorded resolution may follow the event itself, so the full evidence packet can contain reports of a known outcome. We use resolution-based publication cutoffs as a sensitivity check on evidence availability.

\subsection{Models and Evaluation Matrix}
\label{sec:models}

We evaluate Qwen2.5-7B-Instruct, Qwen3-32B, and GPT-OSS-120B \citep{alibaba2024qwen,qwen2025qwen3,openai2025gptoss}. The full-benchmark sweep crosses all nine prompts with all three models and six temperatures, $T\in\{0,.25,.75,1.25,1.75,2\}$, for 255,960 scheduled forecasts. The sweep uses a 2,048-token cap and Qwen3 with thinking disabled. Qwen uses greedy decoding at $T=0$ and default sampling parameters otherwise. The hosted GPT-OSS records preserve the requested temperature; its reasoning effort and other provider-side decoding settings are unknown. The parser normalizes recoverable values and marks missing, invalid, or out-of-range outputs as failures.

\subsection{Metrics and Paired Tests}
\label{sec:metrics}

\paragraph{Metrics.}
Brier is the primary outcome. For emitted labels, we report overall accuracy and recall separately for \yes{} and \no{}. Balanced accuracy averages those two recalls equally. We use log loss and expected calibration error as supplementary probability diagnostics.

\paragraph{Paired tests.}
In the full sweep we pair each structured prompt with V0 on the same question, model, and temperature, giving 144 prompt contrasts. We use 10,000 question-bootstrap draws for percentile intervals and 10,000 two-sided sign flips with plus-one correction \citep{efron1993bootstrap,phipson2010permutation}. We call a sweep contrast significant when its 95\% interval excludes zero and its Benjamini--Hochberg $q$-value is below .05 across the 144 tests for that metric and confidence reading \citep{benjamini1995controlling}. Intervals for the direct-probability experiments are pointwise. Both approaches condition on the generations observed.

\subsection{Evaluation Cohorts and Comparisons}
\label{sec:ablations}

The full sweep measures label accuracy and sensitivity to the confidence interpretation. To evaluate event probabilities directly, we replace the confidence field with $P(\yes)$ and use two samples stratified by outcome and number of articles. The 100-question sample compares prompts across the three models at $T=0$. The 255-question panel measures prompt effects and, for GPT-OSS and Qwen3, effects of the reasoning setting. The panel includes 90 \yes{} and 165 \no{} outcomes.

\begin{table}[!htb]
\centering\small
\setlength{\tabcolsep}{3pt}
\begin{tabular}{@{}lrrl@{}}
\toprule
Cohort & Questions & Models & Numeric field \\
\midrule
Full sweep & 1,580 & 3 & Confidence \\
Prompt sample & 100 & 3 & Direct $P(\yes)$ \\
Shared panel & 255 & 3 & Direct $P(\yes)$ \\
\bottomrule
\end{tabular}
\caption{Evaluation cohorts. Each uses nine prompts and fixed evidence within question.}
\label{tab:study-designs}
\end{table}

\paragraph{Shared-panel settings.}
Qwen2.5 uses a 4-bit GGUF checkpoint with greedy decoding. GPT-OSS uses low and high reasoning effort on the same Vertex AI endpoint at $T=0$. Both models have a 2,048-token cap. Qwen3 uses a 4-bit AWQ checkpoint at $T=.6$, with thinking off and on under the same 8,192-token cap and sampling settings. Each question--prompt--setting combination has one generation.

\paragraph{Paired probability estimates.}
We score only jointly valid outputs for a paired contrast and report how many pairs remain. Qwen2.5, GPT-OSS, and the 100-question sample weight outcome and article-count strata to the full benchmark. The Qwen3 thinking contrast weights questions equally. Both reasoning contrasts average matched prompt differences within question before resampling questions. We use 10,000 bootstrap draws. A coverage sensitivity sets $P(\yes)=.5$ for invalid responses so every scheduled pair contributes to the reasoning comparisons. Some full-sweep diagnostics use the original failure penalty of Brier 1.

\paragraph{Comparators and controls.}
A two-stage baseline uses the neutral prompt and recalibrates its probabilities with isotonic regression fitted on four question folds at a time \citep{niculescu2005predicting}. We score each probability on its held-out fold. Five generations per condition at $T=.75$ give a narrower test of sampling variation for V0, V4, and V8.

\section{Results}
\label{sec:results}

\subsection{Brier Score for Direct Event Probabilities}
\label{sec:results-rq1}
\label{sec:explicit-probabilities}

In the 100-question sample, the 24 paired Brier intervals include zero or favor the neutral prompt. For example, asking GPT-OSS to express uncertainty explicitly (V7) increases Brier by .0154 (95\% CI [.0026,.0295]). Asking Qwen3 to assess source credibility (V4) gives an estimate of $-.0047$ [$-.0270,+.0186$], leaving both practically relevant gains and losses plausible. Across the prompts, up to 7.0\% of outputs give a categorical answer that disagrees with the reported probability after stratum weighting.

\paragraph{Prompt structure on the shared panel.}
All eight structured prompts lower Qwen2.5 Brier in pointwise paired intervals. The reasoning-steps prompt (V6) has the lowest observed Brier (.2233, versus .2913 for V0), while emitted-label accuracy falls from 73.6\% to 72.4\%. In a post hoc comparison restricted to the 218 pairs where each probability agrees with its own label, the unweighted Brier difference reverses from $-.0680$ across all valid pairs to $+.0112$. This locates the observed gain in label--probability disagreements. The corresponding prompt intervals for GPT-OSS and Qwen3 either span zero or favor the neutral prompt.

\begin{table}[!htb]
\centering\small
\setlength{\tabcolsep}{3pt}
\begin{tabularx}{\columnwidth}{@{}Xrr@{}}
\toprule
Comparison & Pairs & $\Delta$Brier [95\% CI] \\
\midrule
Qwen2.5 V6 vs.\ V0 & 254 & $-.0676$ [$-.1030,-.0338$] \\
Qwen3 thinking on/off & 1,757 & $-.0307$ [$-.0471,-.0147$] \\
GPT-OSS high/low & 1,833 & $-.0142$ [$-.0249,-.0035$] \\
\bottomrule
\end{tabularx}
\caption{Selected comparisons on the same 255 questions with direct $P(\yes)$. Differences are first condition minus second; negative values favor the first. Counts are jointly valid question--prompt pairs. The Qwen2.5 row shows its lowest observed Brier among eight structured prompts.}
\label{tab:shared-panel-summary}
\end{table}

\begin{figure*}[t]
  \centering
  \includegraphics[width=\textwidth]{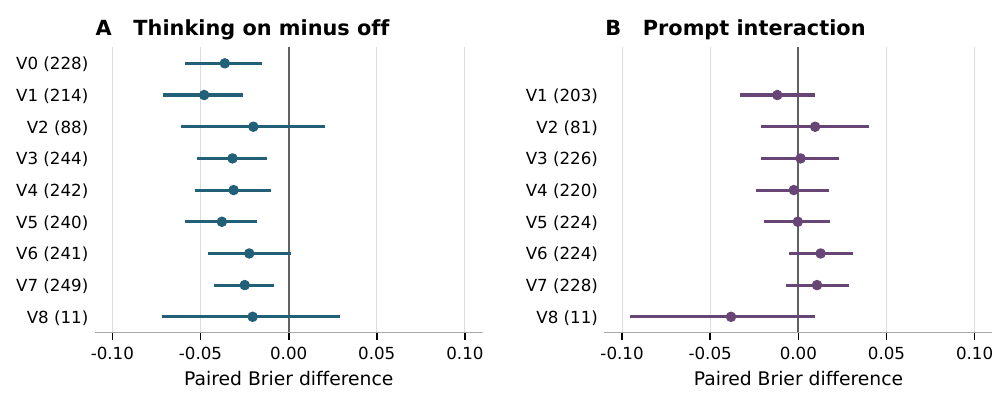}
  \caption{Qwen3-32B-AWQ with explicit $P(\yes)$ on the same 255 questions. \textbf{A} Thinking-on minus thinking-off Brier by prompt. Negative values favor thinking on. \textbf{B} The change in each prompt's Brier contrast with V0 between modes. Negative values favor the structured prompt more with thinking on. Parentheses give common valid question counts and lines show pointwise 95\% question-bootstrap intervals. Panel B requires all four outputs.}
  \label{fig:qwen3-reasoning-effects}
\end{figure*}

\paragraph{Reasoning settings on the shared panel.}
Qwen3 thinking improves paired Brier (Table~\ref{tab:shared-panel-summary}). Validity rises from 1,769 to 2,022 out of 2,295 responses. The neutral fallback for invalid outputs gives $\Delta$Brier $-.0410$ [$-.0551,-.0269$]. The between-mode change in each structured prompt's advantage over V0 is uncertain, with all eight interaction intervals spanning zero (Figure~\ref{fig:qwen3-reasoning-effects}).

Higher GPT-OSS effort also lowers Brier on valid pairs. Validity falls from 2,142 to 1,922 out of 2,295, with 196 responses reaching the token cap at high effort. With the neutral fallback, the difference is $-.0078$ [$-.0168,+.0015$]. The apparent benefit depends more strongly on which responses are scored than in the Qwen3 comparison.

\subsection{What the Confidence Field Measures}

\label{sec:results-rq2}

The same stored answers yield very different Brier rankings under the two confidence readings. Of the 144 prompt contrasts, the selected-answer reading yields one significant Brier improvement and 77 degradations. Reading the field directly as $P(\yes)$ yields 103 improvements and one degradation. Thus, conclusions about probability quality in the full sweep are conditional on what the number represents.

To test which reading better describes the recorded numbers, we separately ask the same three models, on 100 questions and five prompts, for confidence in their selected answer and for the probability of a \yes{} outcome. For original \no{} answers, the ambiguous confidence is closer on average to the explicit selected-answer confidence in all 15 model--prompt comparisons. The direction persists when both elicitation formats emit \no{}. This check favors the selected-answer reading descriptively, while the full-sweep instructions leave the field's meaning open.

\paragraph{Calibration baseline.}
The smoothed category-frequency reference has Brier .224. It is retrospective because its smoothing prior uses the full benchmark's outcome rate. Under the selected-answer reading, V0 recalibration reduces held-out Brier from .1594 to .1479 for GPT-OSS, .1874 to .1696 for Qwen2.5, and .1997 to .1610 for Qwen3. Applying the same procedure to each structured prompt shrinks the average Brier penalty relative to calibrated V0 to .0052, .0036, and .0015, respectively.

\paragraph{Where Brier changes come from.}
\label{sec:decomposition}

Across the sweep, structured prompts flip 7.7\% of GPT-OSS labels, 10.0\% of Qwen2.5 labels, and 10.8\% of Qwen3 labels, on average. To describe where Brier changes come from under the selected-answer reading, we substitute the changed categorical answer and confidence one at a time and average the two possible substitution orders. This Shapley allocation \citep{shapley1953value} splits the observed difference into an answer contribution $D_a$ and a confidence contribution $D_c$. Under direct $P(\yes)$, only the number enters the score and $D_a=0$.

Averaged across the 48 cells per model, confidence has the larger positive contribution for GPT-OSS ($D_c=+.0079$) and Qwen3 ($D_c=+.0104$). For Qwen2.5, answer changes increase loss ($D_a=+.0121$) while confidence changes partly offset it ($D_c=-.0031$). The confidence penalties for GPT-OSS and Qwen3 are concentrated on questions V0 answers correctly.

\subsection{Emitted-Label Accuracy}
\label{sec:results-rq3}

At $T=0$, V0 achieves 76.73\% accuracy, compared with 64.8\% for the always-\no{} reference. All eight structured prompts have lower point estimates when we average the three models within question (Table~\ref{tab:variant-aggregate}). Six paired intervals lie below zero. Credibility (V4) and temporal anchors (V8) differ by less than .2 percentage points, with intervals spanning zero. The conditions prompt (V5) has the largest loss, 2.43 points (95\% CI $[-3.27,-1.56]$).

\begin{table}[!htb]
\centering\small
\setlength{\tabcolsep}{2.5pt}
\begin{tabular}{@{}lrrrrl@{}}
\toprule
\textbf{Prompt} & \textbf{Yes} & \textbf{No} & \textbf{Bal.} & \textbf{Acc.} & $\Delta$\textbf{Acc. [95\% CI]} \\
\midrule
V0 & 69.96 & 80.40 & 75.18 & 76.73 & -- \\
V1 & 73.44 & 75.78 & 74.61 & 74.96 & $-1.77\, [-2.51,-1.05]$ \\
V2 & 72.60 & 76.79 & 74.70 & 75.32 & $-1.41\, [-2.11,-0.74]$ \\
V3 & 73.74 & 75.39 & 74.57 & 74.81 & $-1.92\, [-2.66,-1.16]$ \\
V4 & 69.90 & 80.31 & 75.11 & 76.65 & $-0.08\, [-0.78,+0.59]$ \\
V5 & 75.78 & 73.50 & 74.64 & 74.30 & $-2.43\, [-3.27,-1.56]$ \\
V6 & 73.32 & 76.76 & 75.04 & 75.55 & $-1.18\, [-1.86,-0.51]$ \\
V7 & 74.10 & 75.94 & 75.02 & 75.30 & $-1.43\, [-2.17,-0.68]$ \\
V8 & 71.22 & 79.49 & 75.36 & 76.58 & $-0.15\, [-0.74,+0.46]$ \\
\bottomrule
\end{tabular}
\caption{Full-cohort emitted-label comparison at $T=0$, averaging three models within each of 1,580 matched questions. Yes and No give the percentage of each outcome class classified correctly (556 Yes, 1,024 No); Bal. averages the two. Changes from V0 are overall accuracy percentage points, with pointwise 95\% question-bootstrap intervals conditional on the observed generations.}
\label{tab:variant-aggregate}
\end{table}

The class-specific rates explain the pooled V5 accuracy loss. Compared with V0, V5 correctly classifies 5.82 points more \yes{} questions and 6.90 points fewer \no{} questions. V8 has the highest balanced-accuracy point estimate (75.36\%, versus 75.18\% for V0). These descriptive estimates show the effect of weighting the two outcome classes equally; the paired intervals in Table~\ref{tab:variant-aggregate} refer to overall accuracy.

Accuracy and Brier can favor different prompts. In the full sweep at $T=0$, Qwen3 V4 raises accuracy from 72.28\% to 73.99\% relative to V0 while increasing selected-answer Brier from .200 to .203.

\section{Evidence and Output Sensitivity}
\label{sec:output-controls}

\begin{figure*}[t]
    \centering
    \includegraphics[width=.96\textwidth]{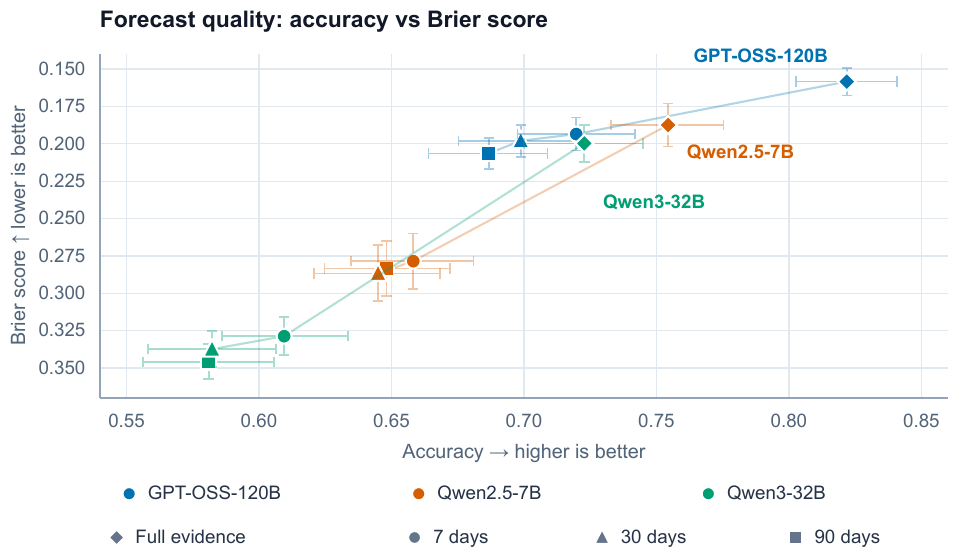}
    \caption{Effect of evidence cutoffs on V0 Brier and emitted-label accuracy. Every point for a model uses the same sampling temperature ($T=.25$ for GPT-OSS and $T=0$ for both Qwen models). Scores under Eq.~\eqref{eq:probability} use questions valid at every cutoff for that model. Error bars show pointwise 95\% question-bootstrap intervals.}
    \label{fig:lead-time}
\end{figure*}

\paragraph{Evidence access.}

Figure~\ref{fig:lead-time} compares full evidence with cutoffs at 7, 30, and 90 days before recorded resolution. At seven days, 32.2\% of questions retain an article; Qwen2.5 and Qwen3 Brier rise to .279 and .329 under the selected-answer reading, compared with .224 for the retrospective category reference. The rankings remain sensitive to confidence interpretation at the 30-day cutoff. A separate cutoff based on the question's stated deadline retains dated articles for 16 of 30 questions. Both cutoff designs change the timing and amount of evidence.

To check whether a contemporaneous baseline was feasible, we matched 75 benchmark questions to dated Metaculus community probabilities in ForecastBench \citep{karger2025forecastbench}. Three have an archived article with an explicit timezone before the crowd timestamp. Their article versions and pre-event status still require verification.

\paragraph{Sampling and response validity.}
With five V0 generations at $T=.75$, label flips between repeated calls average 1.21--6.57\% across models. For V4 and V8, intervals for the excess flip rate over V0 repetitions all include zero. Requiring five valid generations in both prompts leaves 51 Qwen3 questions for the V0--V8 estimate. Response format can also drive coverage: accepting date strings in a list for Qwen3 V8 on the shared panel increases paired coverage from 11 to 246 without relaxing the probability checks.

\paragraph{Supplied evidence and output requirements.}

Removing articles worsens Brier for all three models on a 100-question control. Removing the rationale lowers Qwen3 Brier by .0155 (95\% CI [.0040,.0299]); the other models' intervals span zero. A 20-question control places the same temporal instructions in the rationale or in a separate field. Its Brier estimates are inconclusive for GPT-OSS and Qwen3, with sparse valid outputs for Qwen2.5. Differences in response length and validity leave the separate contributions of content and formatting uncertain.

\section{Discussion}

Choosing a prompt by accuracy can yield a different choice than choosing it by Brier, because probability quality depends on calibration and how well probabilities separate positive and negative outcomes. When choosing a reasoning setting, coverage matters as well: GPT-OSS's higher effort delivers lower Brier on the questions where both outputs are usable, while its response failures weaken that improvement under the neutral fallback.

The results leave room for effects that matter in practice. For example, all 16 pointwise 90\% intervals comparing Qwen3's structured prompts with V0 within a thinking mode extend outside an illustrative equivalence range of $\pm.005$ Brier. The contrast between instruction types is also distinct from the question of whether an explanation is informative. Completeness ranks first in the rationale-based correctness classifiers that omit numeric confidence. With numeric and other output controls, adding judge ratings changes held-out correctness AUROC by $-.006$, $+.016$, and $+.014$ for GPT-OSS, Qwen2.5, and Qwen3 respectively. These descriptive comparisons leave the causal role of explanation quality open.

\section{Conclusion}

Structured rationale prompts have model- and setting-dependent effects on reported probabilities. Qwen3 thinking provides the clearest Brier gain on the shared panel, including when invalid responses receive a neutral probability. The full-benchmark sensitivity shows why probability evaluation needs a clearly defined output field. A prospective comparison with crowd probabilities or market prices requires dated forecasts and evidence available at a common pre-outcome cutoff.

\section{Limitations}

The evidence-timing checks cannot establish whether the outcome was unknown at a given publication timestamp. The cutoffs also change evidence quantity, and possible information from model training remains uncontrolled \citep{li2026ignorance}. The archive does not support a reliable comparison with a contemporaneous crowd forecast.

The benchmark covers resolved binary questions with selected news evidence and three models. Class-specific recall complements overall accuracy when outcome prevalence differs. The main accuracy experiment uses Qwen3 with thinking disabled, and the historical reasoning effort of GPT-OSS is unknown. The Qwen3 follow-up studies one quantized checkpoint and one sampling configuration.

V0 requests a neutral rationale, so the main experiment measures changes from that prompt. A smaller experiment removes the rationale entirely. Wording, output fields, verbosity, and generation burden can change together. The placement and order controls bound what we can conclude about individual prompt features.

The historical confidence field admits two interpretations that reverse probability-score rankings. The explicit-probability experiments use fresh outputs on smaller samples. The main experiments have one generation per question and condition, so paired intervals capture question variation conditional on the observed generations. Five-generation controls cover V0, V4, and V8 on a smaller sample. Strict schema validation can change the questions included in a comparison. The human assessment uses one annotator and an error-enriched V0 sample; automated judge and perturbation results describe associations and sensitivity within their evaluation settings.

Results are conditional on the evidence pipeline: retrieval, article selection, extraction, summary generation, forecasting-summary metadata, and publication-date parsing. The released dataset includes article URLs, publication metadata, extracted text where available, and generated summaries, supporting source retrieval and verification of the supplied evidence. Released predictions and input checksums support reproduction of the statistical analysis from a fixed snapshot. Re-running live retrieval may return changed webpages or a different article set; reproduction should therefore use the released evidence rather than newly retrieved content.

\section{Ethical Considerations}

Forecasts about policy, finance, public health, or security can influence consequential decisions. A fluent rationale may create misplaced trust in an incorrect or overconfident probability. These systems are better suited to decision support than autonomous decision making, with human review, explicit probability reporting, calibration monitoring, and inspection of source content and publication dates. The blinded manual validation was performed by one author without compensation; no external annotators were recruited. Model- and prompt-specific performance differences also caution against transferring a validated template to another system without re-evaluation.

The study uses public forecasting questions and news sources. Source URLs support article retrieval and evidence verification. Third-party question and article text remain subject to their original terms; the released materials do not grant additional rights to that content.

\bibliography{acl_refs}

\FloatBarrier
\appendix
\raggedbottom

\section{Supplementary Results}

\label{sec:supplementary-tables}

The interval from question publication to recorded resolution has a median of 42.0 days and an interquartile range of 14.0 to 84.2 days. Category tags overlap. Finance, economy, and geopolitics tag 343, 314, and 267 questions respectively. Politics, elections, and AI tag 220, 175, and 145.

\begin{figure}[!htb]
\centering
\includegraphics[width=.79\columnwidth]{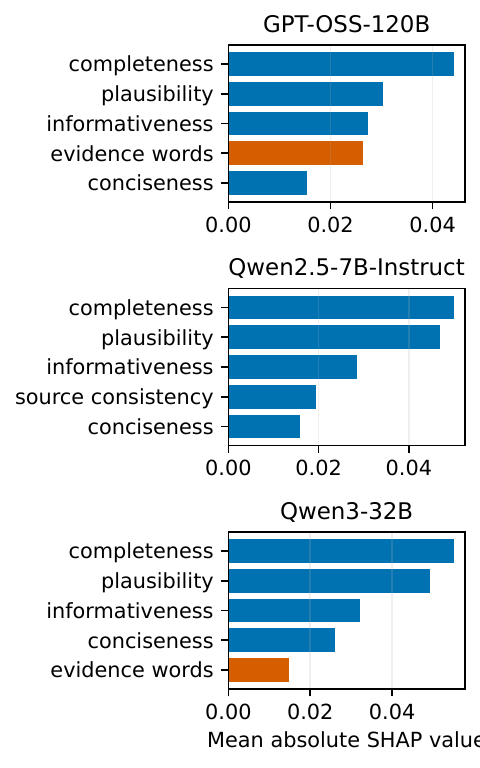}
\caption{SHAP feature importance for the correctness classifiers. Bar lengths are mean absolute SHAP values and show the magnitude of each feature's contribution to classifier predictions. These classifiers omit numeric forecast confidence.}
\label{fig:shap-appendix}
\end{figure}

\paragraph{Correctness classifier.}
The main-study attribution uses per-model random forests \citep{breiman2001random} with grouped five-fold cross-validation. The available classifier implementation specifies 300 trees, depth 6, minimum leaf 10, balanced-subsample weighting, and seed 42; run-specific overrides were not recorded. Figure~\ref{fig:shap-appendix} shows the five highest-ranked features by mean absolute SHAP value \citep{lundberg2017unified}. Completeness leads the rankings for all three models. These values describe the saved classifiers. Section~\ref{sec:stored-judge-controls} reports the separate analysis that controls for numeric forecast confidence.

\begin{appendixtable}
\centering
\small
\begin{tabular}{@{}llrr@{}}
\toprule
\textbf{Judge} & \textbf{Human criterion} & $\boldsymbol{\kappa}$ & \textbf{Agree} \\
\midrule
Gemma & Hallucination & .177 & 71\% \\
Gemma & Evidence consistency & .178 & 73\% \\
Gemma & Usefulness & .218 & 74\% \\
Kimi & Hallucination & .090 & 59\% \\
Kimi & Evidence consistency & .095 & 59\% \\
Kimi & Usefulness & .170 & 63\% \\
\bottomrule
\end{tabular}
\caption{Agreement on 100 error-enriched V0 examples from one annotator. Human No/Partial/Yes ratings are coded 0/.5/1; thresholding at $\geq .5$ merges Partial and Yes.}
\label{tab:human-agreement}
\end{appendixtable}

\begin{appendixtable}
\centering
\small
\begin{tabular}{@{}lrrr@{}}
\toprule
\textbf{Model} & $\boldsymbol{\Delta}$\textbf{Brier} & $\boldsymbol{\Delta}$\textbf{ECE} & $\boldsymbol{\Delta}$\textbf{Conf.} \\
\midrule
Qwen2.5-7B & +.011 & +.009 & -.013 \\
Qwen3-32B & +.024 & +.012 & -.073 \\
GPT-OSS-120B & +.018 & +.026 & -.029 \\
\bottomrule
\end{tabular}
\caption{V7 uncertainty language minus V0 at $T=0$. Positive error deltas are harmful.}
\label{tab:uncertainty}
\end{appendixtable}

\begin{appendixtable}
\centering
\small
\setlength{\tabcolsep}{3pt}
\begin{tabular}{@{}lcc@{}}
\toprule
\textbf{Model setting} & \textbf{V10} & \textbf{V12} \\
\midrule
Qwen2.5, $T=0$ & -.003/+.025 & -.008/+.027 \\
Qwen3, $T=0$ & +.056/+.038 & +.076/+.025 \\
GPT-OSS, $T=.25$ & -.009/-.001 & -.003/+.007 \\
\bottomrule
\end{tabular}
\caption{Auxiliary controls: $\Delta$Brier/$\Delta$accuracy relative to matched V0. Mean rationale word counts for V0/V10 are 45.4/72.8 (Qwen2.5), 55.0/82.6 (Qwen3), and 53.7/50.5 (GPT-OSS). Negative Brier-score differences and positive accuracy differences are beneficial.}
\label{tab:prompt-controls}
\end{appendixtable}

\subsection{Decomposition and Additional Diagnostics}
\label{sec:decomposition-formula}

To split Brier changes under Eq.~\eqref{eq:probability}, let $L(a,c)=(p_{\yes}(a,c)-y)^2$. For baseline $(a_0,c_0)$ and variant $(a_1,c_1)$, we average the two substitution orders, the two-factor Shapley allocation \citep{shapley1953value}:
\begin{align}
D_a &= \tfrac12\{L(a_1,c_0)-L(a_0,c_0) \nonumber\\
&\quad +L(a_1,c_1)-L(a_0,c_1)\},\label{eq:direction}\\
D_c &= \tfrac12\{L(a_0,c_1)-L(a_0,c_0) \nonumber\\
&\quad +L(a_1,c_1)-L(a_1,c_0)\}.\label{eq:confidence}
\end{align}
Their sum equals the observed loss difference. This symmetric accounting divides interactions equally; it does not identify causal mediation. The model summaries in \S\ref{sec:decomposition} weight the 48 cell means equally. The correctness-conditioned summary instead pools matched question--temperature pairs across variants, with slightly unequal variant weights when coverage differs. Under the direct-$P(\yes)$ reading, Brier depends only on $c$, so the answer-direction contribution is zero by definition. Label-flip and raw-confidence measures avoid that dependence.

\begin{appendixtable}
\centering
\small
\begin{tabular}{@{}lcc@{}}
\toprule
\textbf{Baseline} & \textbf{Brier} & \textbf{Acc.} \\
\midrule
50\% probability & .250 & -- \\
Global base rate & .228 & .648 \\
Category rate (leave-one-out) & .225 & .647 \\
Smoothed category rate & \textbf{.224} & \textbf{.648} \\
\bottomrule
\end{tabular}
\caption{Label-derived non-LLM references. Category counts exclude the target; smoothing uses the full-benchmark global mean.}
\label{tab:empirical-baselines}
\end{appendixtable}
\begin{appendixtable}
\centering
\small
\setlength{\tabcolsep}{3pt}
\begin{tabular}{@{}lcc@{}}
\toprule
\textbf{Model} & \textbf{With FRS} & \textbf{Without FRS} \\
\midrule
GPT-OSS-120B & .166/.821 & \textbf{.153}/.821 \\
Qwen2.5-7B & \textbf{.200}/.734 & .229/.699 \\
Qwen3-32B & \textbf{.214}/.712 & .232/.688 \\
\bottomrule
\end{tabular}
\caption{Brier score/accuracy for the Forecasting-Ready Summary (FRS) ablation at $T=0$, averaged over prompts.}
\label{tab:frs-ablation}
\end{appendixtable}

\subsection{Additional Analyses of Forecast Outputs}

Word-count correlations with judge attributes range from $-.312$ to $-.009$; 90.3\% of prompt-effect directions persist after partialling out word count. This adjustment does not replace randomized length matching.

\paragraph{Prompt averaging.}
A fixed V0--V8 probability average changes selected-answer Brier by $-.0061/-.0002/+.0084$, whereas all direct-$P(\yes)$ differences are negative (Table~\ref{tab:stored-ensemble}). Rankings after recalibration and prompt averaging also depend on the probability convention.

The extended result tables report raw confidence, Yes rates, discrimination, and model-specific prompt effects. The article-count analysis compares different question cohorts. The FRS ablation measures partial ranking stability across nine prompts, and the historical schema groups also differ in rationale content.

\begin{appendixtable}
\centering\small
\setlength{\tabcolsep}{3pt}
\begin{tabular}{lrrrr}
\toprule
Model & Articles & $N$ & Accuracy & Brier$_S$ \\
\midrule
GPT-OSS & 0 & 96 & 0.712 & 0.224 \\
GPT-OSS & 1 & 428 & 0.821 & 0.168 \\
GPT-OSS & 2 & 209 & 0.785 & 0.189 \\
GPT-OSS & 3 & 847 & 0.831 & 0.148 \\
Qwen2.5 & 0 & 96 & 0.641 & 0.261 \\
Qwen2.5 & 1 & 428 & 0.774 & 0.179 \\
Qwen2.5 & 2 & 209 & 0.644 & 0.267 \\
Qwen2.5 & 3 & 847 & 0.764 & 0.180 \\
Qwen3 & 0 & 96 & 0.545 & 0.298 \\
Qwen3 & 1 & 428 & 0.774 & 0.179 \\
Qwen3 & 2 & 209 & 0.607 & 0.274 \\
Qwen3 & 3 & 847 & 0.730 & 0.196 \\
\bottomrule
\end{tabular}
\caption{Neutral-prompt results by available article count, averaging valid predictions across six temperatures. $N$ counts benchmark questions per stratum; Brier uses Eq.~\eqref{eq:probability}. Strata differ in question composition, so their differences are descriptive.}
\label{tab:article_strata}
\end{appendixtable}

\begin{table}[!htb]
\centering\small
\setlength{\tabcolsep}{3pt}
\begin{tabular}{lrrr}
\toprule
Model & $N$ & Accuracy $\rho$ & Brier$_S$ $\rho$ \\
\midrule
GPT-OSS & 1574 & 0.383 & 0.967 \\
Qwen2.5 & 1580 & 0.750 & 0.733 \\
Qwen3 & 1580 & 0.812 & 0.967 \\
\bottomrule
\end{tabular}
\caption{Spearman correlations of V0--V8 rankings with versus without FRS at $T=0$. All 18 conditions share the same question intersection within each model. Brier uses selected-answer probabilities. Ranking stability is partial; these are descriptive correlations across nine prompts.}
\label{tab:frs_rank_stability}
\end{table}

\section{Calibration and Output Diagnostics}
\label{sec:stored-followup}

These analyses use main-experiment responses. Scores use selected-answer ($S$; Eq.~\eqref{eq:probability}) or direct ($D$; $P(\yes)=c$) probabilities. The probability-instruction comparison (\S\ref{sec:fresh-elicitation}) uses separate responses.

\subsection{Held-Out Recalibration}
\label{sec:stored-recalibration}

Across the main-output diagnostics, the same 1,580 questions have valid V0--V8 outputs in all models at $T=0$, except for pooled mixed-effects and selected-temperature judge analyses. Negative Brier changes favor the tested condition. Pointwise percentile 95\% intervals use 10,000 question-bootstrap resamples, seed 42, without multiplicity adjustment \citep{efron1993bootstrap}.

We assign questions to five shared folds using an outcome-free seed-42
permutation: each fit uses 1,264 training questions and predicts the remaining
316. Every model, prompt and probability reading is fitted separately.
The sigmoid is $\mathrm{logistic}(ap+b)$ on raw $p$, with training-only
Platt target smoothing; isotonic regression is increasing and clips
out-of-range inputs \citep{niculescu2005predicting}.
Table~\ref{tab:stored-calibration} reports held-out Brier scores and the
equal-weight mean of the eight paired V1--V8 differences from V0.
Recalibration attenuates the selected-answer prompt penalties, without
eliminating them for every model.

\begin{table}[!htb]
\centering\small
\setlength{\tabcolsep}{3pt}
\begin{tabular}{@{}llrrr@{}}
\toprule
Model & Reading & Raw & Sigmoid & Isotonic \\
\midrule
\multicolumn{5}{@{}l}{\textit{V0 Brier score}} \\
GPT-OSS & $S$ & .1594 & .1493 & .1479 \\
Qwen2.5 & $S$ & .1874 & .1745 & .1696 \\
Qwen3 & $S$ & .1997 & .1694 & .1610 \\
GPT-OSS & $D$ & .3658 & .2268 & .2226 \\
Qwen2.5 & $D$ & .4767 & .2266 & .2256 \\
Qwen3 & $D$ & .4011 & .2194 & .2177 \\
\midrule
\multicolumn{5}{@{}l}{\textit{Mean V1--V8 Brier change from V0}} \\
GPT-OSS & $S$ & $+.0078$ & $+.0051$ & $+.0052$ \\
Qwen2.5 & $S$ & $+.0137$ & $+.0040$ & $+.0036$ \\
Qwen3 & $S$ & $+.0155$ & $+.0046$ & $+.0015$ \\
GPT-OSS & $D$ & $-.0101$ & $-.0014$ & $-.0033$ \\
Qwen2.5 & $D$ & $-.0065$ & $+.0003$ & $-.0017$ \\
Qwen3 & $D$ & $-.0329$ & $-.0057$ & $-.0051$ \\
\bottomrule
\end{tabular}
\caption{Five-fold question-held-out recalibration. Each score and paired
contrast uses 1,580 questions. The lower panel recalibrates both the tested
variant and V0 using their own training-fold fits.}
\label{tab:stored-calibration}
\end{table}

The reliability--resolution decomposition uses ten fixed equal-width bins
and the bin mean probability \citep{murphy1973partition}. For the original
varying probabilities, we retain the within-bin variance--covariance
residual: $\mathrm{BS}=\mathrm{REL}-\mathrm{RES}+\mathrm{UNC}+R$.
Here $R=\sum_k w_k[\mathrm{Var}_k(p)-2\mathrm{Cov}_k(p,y)]$; thus the
reported accounting is exact rather than treating the binned score as the
raw score. Within-bin empirical moments use divisor $n_k$.
Table~\ref{tab:stored-murphy} gives the mean paired accounting differences.
Calibrated-score intervals in the reproducibility materials condition
on fixed out-of-fold predictions, without refitting calibrators inside each
bootstrap. They do not fully quantify calibration-training uncertainty.
These held-out checks do not validate a pre-event evidence cutoff.

\begin{appendixtable}
\centering\small
\setlength{\tabcolsep}{3pt}
\begin{tabular}{@{}lrrrr@{}}
\toprule
Model & $\Delta$BS & $\Delta$REL & $\Delta$RES & $\Delta R$ \\
\midrule
GPT-OSS & $+.007782$ & $+.004199$ & $-.004088$ & $-.000505$ \\
Qwen2.5 & $+.013734$ & $+.010853$ & $-.002858$ & $+.000023$ \\
Qwen3 & $+.015537$ & $+.013638$ & $-.002071$ & $-.000172$ \\
\bottomrule
\end{tabular}
\caption{Mean raw selected-answer V1--V8 differences from V0.
$\Delta\mathrm{BS}=\Delta\mathrm{REL}-\Delta\mathrm{RES}+\Delta R$;
uncertainty cancels on matched questions. Display rounding can affect the
last digit of the sum; unrounded released values preserve the identity.}
\label{tab:stored-murphy}
\end{appendixtable}

\subsection{Fixed Prompt Ensemble}
\label{sec:stored-ensemble}

We average all nine V0--V8 probabilities with fixed equal weights, converting
each output under the stated reading before averaging. No best-prompt
selection or outcome-fitted ensemble weights are used.
Table~\ref{tab:stored-ensemble} shows that the selected-answer reading has
no uniform ensemble benefit; all direct-reading Brier changes are negative.
The contrast remains probability-convention dependent.

\begin{table}[!htb]
\centering\small
\setlength{\tabcolsep}{3pt}
\begin{tabular}{@{}llrrl@{}}
\toprule
Model & Read. & V0 & Ensemble & $\Delta$ [95\% CI] \\
\midrule
GPT-OSS & $S$ & .1594 & .1533 & \shortstack[l]{$-.0061$\\$[-.0112,-.0011]$} \\
Qwen2.5 & $S$ & .1874 & .1872 & \shortstack[l]{$-.0002$\\$[-.0068,+.0066]$} \\
Qwen3 & $S$ & .1997 & .2081 & \shortstack[l]{$+.0084$\\$[+.0044,+.0122]$} \\
GPT-OSS & $D$ & .3658 & .3450 & \shortstack[l]{$-.0208$\\$[-.0262,-.0155]$} \\
Qwen2.5 & $D$ & .4767 & .4702 & \shortstack[l]{$-.0066$\\$[-.0084,-.0047]$} \\
Qwen3 & $D$ & .4011 & .3683 & \shortstack[l]{$-.0328$\\$[-.0365,-.0291]$} \\
\bottomrule
\end{tabular}
\caption{Fixed V0--V8 ensemble Brier scores and paired ensemble-minus-V0
differences, with pointwise question-bootstrap intervals ($N=1,580$).}
\label{tab:stored-ensemble}
\end{table}

\subsection{Judge Scores After Numeric Controls}
\label{sec:stored-judge-controls}

Four classifier arms share rows and five question-grouped folds. The first
uses only recorded numeric confidence; the second uses only the six mean
judge attributes. The other two test their incremental value after controls.
Controls include raw confidence (also direct $P(\yes)$), selected-answer
$P(\yes)$, emitted answer direction, prompt, training-fold category flags,
temperature, validity and rationale/evidence lengths. The augmented arm
adds the six mean Gemma/Kimi judge attributes. Random forests use 300 trees,
depth 6, minimum leaf 10, balanced-subsample weights and seed 42
\citep{breiman2001random}. Judge scores add modest pooled held-out
discrimination for the Qwen models but not GPT-OSS
(Table~\ref{tab:stored-judge-controls}). These AUROC differences are descriptive; no interval or significance
test is reported.

\begin{appendixtable}
\centering\small
\setlength{\tabcolsep}{2pt}
\begin{tabular}{@{}lrrrr@{}}
\toprule
Model & $c$ only & Judge only & Controls & +Judge \\
\midrule
GPT-OSS & .6934 & .6444 & .7358 & .7301 \\
Qwen2.5 & .6239 & .7011 & .7565 & .7723 \\
Qwen3 & .6788 & .7139 & .7861 & .7998 \\
\bottomrule
\end{tabular}
\caption{Correctness AUROC on identical held-out rows. Cohorts have
14,212, 14,220 and 14,219 forecasts over 1,580 questions at GPT-OSS $T=.25$
and Qwen $T=0$. All variants of a question stay in one fold.}
\label{tab:stored-judge-controls}
\end{appendixtable}

Held-out TreeSHAP \citep{lundberg2017unified}, on 200 sampled rows
per fold per model, places numeric controls ahead of the highest-ranked
judge attribute in every model. Judges were shown answer and confidence;
their ratings are not blind measurements. Judge-only performance exceeds
raw confidence for Qwen, but can use supplied answer direction and context;
it does not isolate information from the rationale. Correlated features share
attribution, so these results establish neither a unique nor a causal
contribution of rationale quality.

\subsection{Evidence and Baseline Length}
\label{sec:stored-strata}

Tables~\ref{tab:stored-evidence-effects} and
\ref{tab:stored-length-effects} report the mean paired V1--V8 change from
V0 within fixed strata. Accuracy uses emitted labels and is reported in
percentage points. Article count does not control for timing, relevance or
question composition; its contrasts cannot identify a causal quantity effect.
Length quartiles use V0 whitespace word counts, not each tested prompt's
resulting length.

Boundaries are 48/53/60 words for GPT-OSS, 39/44/52 for
Qwen2.5 and 48/54/62 for Qwen3; ties enter the lower group. V0 length is
itself a generated output that may reflect difficulty or baseline behavior.
These strata do not constitute a length-matched intervention.

\begin{appendixtable}
\centering\small
\setlength{\tabcolsep}{3pt}
\begin{tabular}{@{}lrrrrr@{}}
\toprule
Model & Articles & $N$ & $\Delta$Acc. & $\Delta$BS$_S$ & $\Delta$BS$_D$ \\
\midrule
GPT-OSS & 0 & 96 & $-.39$ & $+.0211$ & $-.0232$ \\
GPT-OSS & 1 & 428 & $+.47$ & $+.0017$ & $-.0080$ \\
GPT-OSS & 2 & 209 & $-.42$ & $+.0119$ & $-.0142$ \\
GPT-OSS & 3 & 847 & $-.90$ & $+.0083$ & $-.0086$ \\
\midrule
Qwen2.5 & 0 & 96 & $-5.60$ & $+.0341$ & $-.0080$ \\
Qwen2.5 & 1 & 428 & $-2.42$ & $+.0148$ & $-.0055$ \\
Qwen2.5 & 2 & 209 & $-2.63$ & $+.0128$ & $-.0110$ \\
Qwen2.5 & 3 & 847 & $-1.77$ & $+.0111$ & $-.0058$ \\
\midrule
Qwen3 & 0 & 96 & $-2.73$ & $+.0130$ & $-.0171$ \\
Qwen3 & 1 & 428 & $-2.37$ & $+.0252$ & $-.0436$ \\
Qwen3 & 2 & 209 & $-.48$ & $+.0084$ & $-.0374$ \\
Qwen3 & 3 & 847 & $-.55$ & $+.0127$ & $-.0281$ \\
\bottomrule
\end{tabular}
\caption{Observed article-count strata at $T=0$. Differences average the
eight paired prompt changes within each question, then average questions.}
\label{tab:stored-evidence-effects}
\end{appendixtable}

\begin{appendixtable}
\centering\small
\setlength{\tabcolsep}{3pt}
\begin{tabular}{@{}llrrrr@{}}
\toprule
Model & Quartile & $N$ & $\Delta$Acc. & $\Delta$BS$_S$ & $\Delta$BS$_D$ \\
\midrule
GPT-OSS & Q1 & 447 & $+.06$ & $+.0044$ & $-.0063$ \\
GPT-OSS & Q2 & 354 & .00 & $+.0049$ & $-.0070$ \\
GPT-OSS & Q3 & 433 & $-.06$ & $+.0118$ & $-.0173$ \\
GPT-OSS & Q4 & 346 & $-1.99$ & $+.0101$ & $-.0093$ \\
\midrule
Qwen2.5 & Q1 & 451 & $-2.00$ & $+.0133$ & $-.0085$ \\
Qwen2.5 & Q2 & 359 & $-3.83$ & $+.0247$ & $-.0008$ \\
Qwen2.5 & Q3 & 403 & $-3.13$ & $+.0180$ & $-.0083$ \\
Qwen2.5 & Q4 & 367 & $-.24$ & $-.0012$ & $-.0079$ \\
\midrule
Qwen3 & Q1 & 450 & $-.11$ & $+.0111$ & $-.0326$ \\
Qwen3 & Q2 & 359 & $-1.71$ & $+.0169$ & $-.0329$ \\
Qwen3 & Q3 & 391 & $-1.95$ & $+.0195$ & $-.0355$ \\
Qwen3 & Q4 & 380 & $-1.09$ & $+.0155$ & $-.0304$ \\
\bottomrule
\end{tabular}
\caption{Mean paired V1--V8 effects within baseline-rationale length
quartiles, from shortest (Q1) to longest (Q4), at $T=0$. Accuracy changes
are percentage points.}
\label{tab:stored-length-effects}
\end{appendixtable}

The released analyses also report every prompt contrast for all 18 observed
category labels, including subgroup-minus-complement contrasts and pointwise
intervals for groups with at least 20 questions. Labels overlap across
454 questions and are document categories, not a validated event-type
taxonomy; no labels are invented or combined. These observational comparisons
do not establish category-specific causal mechanisms.

\subsection{Uncertainty Words and Confidence}
\label{sec:stored-literal-language}

Word-marker counts are descriptive text measurements, separate from LLM judgments of rationale quality.
Table~\ref{tab:stored-unlikely} tests literal, case-insensitive occurrences
of the complete word ``unlikely'' in V7. This word predominantly co-occurs
with a NO answer, whereas raw confidence is rarely below .5. Low event
likelihood therefore need not imply low confidence in the selected answer.

\begin{appendixtable}
\centering\small
\setlength{\tabcolsep}{3pt}
\begin{tabular}{@{}lrrrr@{}}
\toprule
Model & Count & NO (\%) & $c<.5$ (\%) & $P_S(\yes)<.5$ (\%) \\
\midrule
GPT-OSS & 844 & 98.7 & 19.2 & 79.4 \\
Qwen2.5 & 628 & 98.4 & 0.0 & 98.4 \\
Qwen3 & 623 & 98.9 & 24.2 & 75.0 \\
\bottomrule
\end{tabular}
\caption{Literal ``unlikely'' in V7 rationales. Counts have denominator
1,580; percentages condition on marker presence. $c$ is raw numeric
confidence and $P_S$ uses the selected-answer conversion.}
\label{tab:stored-unlikely}
\end{appendixtable}

All model--prompt combinations also have coverage and conditional-confidence
diagnostics for fixed high-certainty and uncertainty lexicons in the reproducibility materials.
These measurements do not resolve negation, counterfactuals or the proposition
targeted by the language. Validated verbal--numeric semantic agreement
requires annotation; literal co-occurrence does not establish rationale
faithfulness or determine the intended meaning of confidence in the main experiment.

\subsection{Pooled Mixed-Effects Sensitivity}
\label{sec:stored-mixed}

For each prompt contrast, we fit a linear mixed model to within-question
metric differences across all three models and six temperatures. Categorical
model and temperature effects use sum coding; a question random intercept
accounts for repeated observations \citep{lindstrom_bates_1988}.
Each contrast includes only questions valid in all 18 paired cells, giving
equal weight to models and temperatures. Restricted maximum likelihood uses
statsmodels 0.14.6. All 24 final fits converge with positive question variance;
optimizer fallbacks and exclusions are recorded in the accompanying files.

\begin{table*}[t]
\centering\small
\setlength{\tabcolsep}{9pt}
\begin{tabular}{@{}lrrrr@{}}
\toprule
Prompt & Questions & Accuracy change (pp) & Brier change ($S$) & Brier change ($D$) \\
\midrule
V1 & 1,574 & \shortstack[l]{$-1.84$\\$[-2.39,-1.28]$} & \shortstack[l]{$+.0110$\\$[+.0079,+.0140]$} & \shortstack[l]{$-.0130$\\$[-.0148,-.0111]$} \\
V2 & 1,575 & \shortstack[l]{$-1.37$\\$[-1.85,-0.89]$} & \shortstack[l]{$+.0124$\\$[+.0094,+.0154]$} & \shortstack[l]{$-.0114$\\$[-.0133,-.0095]$} \\
V3 & 1,577 & \shortstack[l]{$-1.67$\\$[-2.19,-1.16]$} & \shortstack[l]{$+.0123$\\$[+.0093,+.0154]$} & \shortstack[l]{$-.0228$\\$[-.0251,-.0205]$} \\
V4 & 1,572 & \shortstack[l]{$+0.13$\\$[-0.29,+0.56]$} & \shortstack[l]{$+.0061$\\$[+.0033,+.0089]$} & \shortstack[l]{$-.0289$\\$[-.0316,-.0262]$} \\
V5 & 1,577 & \shortstack[l]{$-2.56$\\$[-3.20,-1.93]$} & \shortstack[l]{$+.0146$\\$[+.0110,+.0182]$} & \shortstack[l]{$-.0103$\\$[-.0122,-.0084]$} \\
V6 & 1,574 & \shortstack[l]{$-1.00$\\$[-1.45,-0.55]$} & \shortstack[l]{$+.0120$\\$[+.0092,+.0148]$} & \shortstack[l]{$-.0088$\\$[-.0107,-.0068]$} \\
V7 & 1,545 & \shortstack[l]{$-1.25$\\$[-1.77,-0.74]$} & \shortstack[l]{$+.0138$\\$[+.0105,+.0171]$} & \shortstack[l]{$-.0344$\\$[-.0372,-.0316]$} \\
V8 & 1,566 & \shortstack[l]{$-0.12$\\$[-0.51,+0.26]$} & \shortstack[l]{$+.0039$\\$[+.0015,+.0063]$} & \shortstack[l]{$-.0080$\\$[-.0099,-.0062]$} \\
\bottomrule
\end{tabular}
\caption{Pooled prompt-minus-V0 estimates and pointwise 95\% normal-Wald
intervals. Accuracy changes are percentage points; lower Brier is better.
The two Brier readings retain their opposite directions.}
\label{tab:stored-mixed}
\end{table*}

These fits estimate mean changes, not a logistic accuracy model. Accuracy
differences are discrete and Brier differences bounded, so common Gaussian
residual and covariance assumptions are approximations. The question-cluster
bootstrap remains primary: its interval endpoints differ from these Wald
bounds by at most .000148 in original metric units. This sensitivity check
neither measures independent-generation variance nor supplies a V0-repeat
noise floor.

\subsection{Probability-Instruction Comparison}
\label{sec:fresh-elicitation}

We compare two probability instructions under a fixed protocol
on 100 questions,
proportionally sampled within outcome-by-article-count strata (seed 42;
35 YES, 65 NO). For V0/V4/V5/V7/V8 and all three models at $T=0$, each
question received the original schema, which does not define confidence, and an explicit
schema requesting both $P(\yes)$ and confidence in the selected answer.
Instruction order was counterbalanced. Both conditions used the same
question and evidence inputs, with resolution labels removed, and a
2,048-token limit. Model versions, requests and raw responses are recorded
separately from the main experiment. The experiment contains 3,000
forecasts; six preliminary test responses are counted separately.

Threshold accuracy uses Yes when $P(\yes)\geq.5$. Pooled over the five variants on the same 100 questions, emitted-label/threshold accuracies are 81.5/81.5\% for GPT-OSS, 71.0/71.4\% for Qwen2.5, and 75.8/75.6\% for Qwen3. The two decisions differ in 2/498, 8/500, and 11/500 valid explicit responses. GPT-OSS has three exact .5 ties, one of which contributes a disagreement; excluding ties leaves one GPT-OSS disagreement. Neither Qwen has a tie. These are descriptive response counts, not independent question counts.

All 3,000 requested forecasts have saved responses. Parsing retains 988/1,000
GPT-OSS, 1,000/1,000 Qwen2.5 and 999/1,000 Qwen3 responses, without repair.
Among valid explicit outputs, 497/498, 499/500 and 500/500 respectively
satisfy the stated complement relation within $10^{-8}$; the two deviations
are .30 and .02. All 1,498 valid explicit responses place the rationale
after answer and probability fields. This confirms the emitted field order in this
comparison; main-experiment responses retain only parsed fields.

Table~\ref{tab:fresh-elicitation} includes paired responses whose answer
under the main-study instruction is NO, where the two interpretations differ. Distances use proportional population
weights; medians and both-NO sensitivity subsets are provided in the
accompanying CSV. Pointwise intervals resample questions within the original
strata 10,000 times (seed 42), retaining all variants and arms together.

\begin{table*}[t]
\centering\small
\setlength{\tabcolsep}{8pt}
\begin{tabular}{@{}llrrrr@{}}
\toprule
Model & Prompt & NO pairs & Distance to $P(\yes)$ & Distance to selected & Difference [95\% CI] \\
\midrule
GPT-OSS & V0 & 66 & 0.392 & 0.145 & 0.247 [0.164, 0.326] \\
GPT-OSS & V4 & 70 & 0.356 & 0.163 & 0.192 [0.115, 0.269] \\
GPT-OSS & V5 & 62 & 0.464 & 0.114 & 0.350 [0.266, 0.429] \\
GPT-OSS & V7 & 64 & 0.407 & 0.103 & 0.304 [0.237, 0.367] \\
GPT-OSS & V8 & 69 & 0.440 & 0.101 & 0.339 [0.269, 0.403] \\
Qwen2.5 & V0 & 60 & 0.716 & 0.068 & 0.648 [0.586, 0.700] \\
Qwen2.5 & V4 & 57 & 0.698 & 0.071 & 0.627 [0.555, 0.684] \\
Qwen2.5 & V5 & 53 & 0.722 & 0.065 & 0.657 [0.590, 0.715] \\
Qwen2.5 & V7 & 59 & 0.665 & 0.071 & 0.595 [0.505, 0.672] \\
Qwen2.5 & V8 & 60 & 0.712 & 0.061 & 0.651 [0.589, 0.702] \\
Qwen3 & V0 & 56 & 0.499 & 0.104 & 0.395 [0.331, 0.459] \\
Qwen3 & V4 & 60 & 0.365 & 0.143 & 0.222 [0.148, 0.293] \\
Qwen3 & V5 & 52 & 0.439 & 0.132 & 0.307 [0.225, 0.382] \\
Qwen3 & V7 & 49 & 0.398 & 0.156 & 0.241 [0.160, 0.317] \\
Qwen3 & V8 & 53 & 0.474 & 0.154 & 0.320 [0.231, 0.404] \\
\bottomrule
\end{tabular}
\caption{Weighted mean absolute distances from ambiguous confidence $c$
to the probabilities obtained with explicit instructions. Positive differences favor the
selected-answer reading. Each row uses valid paired responses whose
answer under the main-study instruction is NO; intervals are exploratory and pointwise.}
\label{tab:fresh-elicitation}
\end{table*}

Ambiguous confidence is closer on average to explicitly elicited
selected-answer confidence in all 15 model--prompt comparisons; the
both-NO sensitivity has the same direction. Answer changes between arms
are reported separately. Changing the schema can change the forecast;
the comparison supports interpreting confidence as the probability of the
chosen answer in this experiment. It cannot determine the meaning of every
confidence value in the main experiment. Model knowledge and supplied
evidence may contain resolved outcomes, so this experiment tests probability
instructions rather than prospective forecasting performance.


\section{Supplementary Controlled Experiments}
\label{sec:completed-followups}

This section gives condition-level results for the direct-probability experiments and supplementary checks on timing, sampling, output formats, and rationale assessment. The data and scripts identify the specific inputs and generation settings for each comparison.

\subsection{Analyses of the Main Experiment}

\begin{table}[!htb]
\centering\small
\setlength{\tabcolsep}{3pt}
\begin{tabular}{@{}lrrr@{}}
\toprule
Model & $\Delta$Acc. [95\% CI] & $\Delta c$ & $\Delta$Yes \\
\midrule
GPT-OSS & $-.38$ [$-.84,+.09$] & $-.016$ & $+.57$ \\
Qwen2.5 & $-2.03$ [$-2.80,-1.25$] & $-.010$ & $+5.98$ \\
Qwen3 & $-1.26$ [$-1.86,-.65$] & $-.032$ & $+2.62$ \\
\bottomrule
\end{tabular}
\caption{Structured prompts minus V0, averaging six matched temperatures and eight variants within question before bootstrapping question IDs. Accuracy and Yes-rate changes are percentage points; $\Delta c$ is signed raw confidence. Common-question counts are 1,580, 1,580, and 1,577.}
\label{tab:signed-changes}
\end{table}

The nine-prompt comparison at $T=0$ under the 30-day resolution-based date proxy pairs each variant with V0 on 1,565--1,575 valid GPT-OSS questions and all 1,580 questions for each Qwen model. Correction covers 24 comparisons per metric, probability reading, and cohort. No variant significantly improves label accuracy; Qwen3 V7 reduces it by 3.48 points (95\% CI $[-5.25,-1.65]$, $q=.0096$). Under selected-answer confidence, nine Brier differences worsen and two improve; under direct $P(\yes)$, 21 improve and none worsen. Among article-bearing questions (425--430 per pair), no accuracy difference is significant. The probability ambiguity persists under this reduced-access design.

The V13 control requests the rationale before the answer and confidence, but also changes wording. It changes 9.3--15.4\% of matched answers; selected-answer Brier changes by +.0159 for Qwen2.5, approximately zero for Qwen3, and -.0070 for GPT-OSS. Parsed main-study outputs do not establish emitted field order. The 100-question GPT-OSS context-perturbation comparison gives mean absolute probability movements of 15.3--25.6 points over 397 pairs. Responsiveness to masking, contradictions, and actor/date/criterion swaps is not evidence of mechanistic faithfulness.

\subsection{Explicit Probabilities and Repeated Generations}

The 100-question sample is stratified by resolved outcome and article count using seed 42. Each of the nine prompts retains the main-study instructions and schema, replacing confidence with a numeric \texttt{p\_yes}, explicitly defined as the probability of a Yes resolution. There are 900 $T=0$ requests per model. An additional 800 per model supply V4/V8 seeds 43--46 at $T=.75$, reusing the existing V0 seeds 42--46 and V4/V8 seed 42. Four controls on 20 questions add 80 per model. Thus 5,340 new responses are distinct from 2,100 reused repeat records. The 21 adopted preliminary responses per model are subsets of these requests: nine explicit-probability, eight repetition, and four output-control responses. They are included once in 5,340. Responses satisfying the full output schema total 1,750 GPT-OSS, 1,732 Qwen2.5, and 1,647 Qwen3. Thirty additional Qwen3 responses with extra string fields enter only the less restrictive parsing analysis.

Supplementary estimates weight outcome/article strata to the 1,580-question population. For a paired contrast, only questions satisfying the full output schema in both conditions are used, with weights renormalized over represented strata. Differences are not obtained by subtracting marginal means with unequal coverage. Percentile 95\% intervals use 10,000 question bootstrap draws, seed 42, without multiplicity correction \citep{efron1993bootstrap}. Synthetic changes to question criteria have no verified new outcome and receive no Brier score.

Table~\ref{tab:explicit-brier-100} reports the probability comparisons for the 100-question sample.

\begin{table*}[!t]
\centering\small
\setlength{\tabcolsep}{6pt}
\begin{tabular}{@{}lrrr@{}}
\toprule
& GPT-OSS-120B & Qwen2.5-7B-Instruct & Qwen3-32B \\
\midrule
V0 Brier & .132 & .211 & .169 \\
\midrule
Prompt & \multicolumn{3}{c}{Paired $\Delta$Brier from V0 [95\% CI]} \\
V1 & $ +0.0174\ [ +0.00005,+0.0358]$ & $ +0.0221\ [ -0.0147,+0.0602]$ & $ +0.0020\ [ -0.0070,+0.0140]$ \\
V2 & $ +0.0135\ [ -0.0016,+0.0300]$ & $ +0.0118\ [ -0.0250,+0.0496]$ & $ +0.0130\ [ -0.0069,+0.0385]$ \\
V3 & $ +0.0122\ [ -0.0051,+0.0304]$ & $ -0.0044\ [ -0.0388,+0.0311]$ & $ +0.0004\ [ -0.0090,+0.0110]$ \\
V4 & $ +0.0092\ [ -0.0043,+0.0235]$ & $ -0.0010\ [ -0.0381,+0.0366]$ & $ -0.0047\ [ -0.0270,+0.0186]$ \\
V5 & $ +0.0119\ [ -0.0025,+0.0279]$ & $ +0.0082\ [ -0.0247,+0.0426]$ & $ +0.0070\ [ -0.0080,+0.0254]$ \\
V6 & $ +0.0120\ [ -0.0015,+0.0277]$ & $ -0.0067\ [ -0.0495,+0.0359]$ & $ -0.0029\ [ -0.0180,+0.0104]$ \\
V7 & $ +0.0154\ [ +0.0026,+0.0295]$ & $ -0.0064\ [ -0.0426,+0.0308]$ & $ +0.0025\ [ -0.0112,+0.0175]$ \\
V8 & $ +0.0046\ [ -0.0073,+0.0177]$ & $ +0.0030\ [ -0.0198,+0.0267]$ & $ +0.0206\ [ -0.0035,+0.0517]$ \\
\bottomrule
\end{tabular}
\caption{Directly elicited $P(\yes)$ on 100 stratified questions at $T=0$. V0 uses 99/100/100 valid outputs across the respective models. Contrasts pair each structured prompt with V0 on jointly valid questions and weight question strata to the benchmark. Pair counts range from 68 to 100. Negative changes favor the structured prompt. Intervals are pointwise. The positive lower bound for GPT-OSS V1 is 0.000048 before rounding.}
\label{tab:explicit-brier-100}
\end{table*}

GPT-OSS V1's pointwise lower interval endpoint is .0000478. For Qwen3 V2, 68 responses satisfy the full schema and 98 retain all required fields when extra string fields are allowed. Qwen3 V8 has 81 full-schema responses.

\paragraph{Sampling comparator.}
Five generations give ten within-prompt pairs per question. Matched intervention comparisons average five V0/variant pairs, using the same requested seed. Requested hosted seeds do not guarantee shared randomness. Mean unchanged-V0 flip rates and their pointwise intervals are 6.57\% [3.79,9.74], 1.21\% [0,2.78], and 3.69\% [1.63,6.07] for GPT-OSS, Qwen2.5, and Qwen3 on 100/99/98 complete questions. Each paired excess subtracts that question's V0 sampling rate from its intervention rate before stratum weighting; the overall V0 cohort need not match the paired cohort. Every V4/V8 excess interval includes zero. For V8, excesses are $+.82$ [$-.60,+2.44$], $+.38$ [$-.42,+1.37$], and $+1.72$ [$-1.75,+5.42$] points. Averaging V0 and variant sampling rates instead gives GPT-OSS V8 $+1.63$ [.20,3.47], an exploratory comparator-dependent result. Complete V8 repetitions cover 99 GPT-OSS, 100 Qwen2.5, and 51 Qwen3 questions. Paired V0--V8 comparisons cover 99, 99, and 51 questions, respectively; Qwen3 lacks the Yes/no-article stratum, so weights are renormalized. Repeated outputs also show nonzero probability variance.

\paragraph{Requested-length and order controls.}
Twenty questions are stratified by outcome and article count within a 30-question subset (seed 44), without selecting model outputs. Temporal reasoning is placed within the rationale or in a separate field; another arm adds unrelated desk-arrangement text; a fourth changes field order while retaining the separate-temporal instructions and key descriptions. All request 60--80 total explanation words. The Yes/two-article stratum is absent; weights renormalize over observed strata. Mean emitted lengths are approximately 67--76 words for GPT-OSS, 39--52 for Qwen2.5, and 50--57 for Qwen3. Requested length therefore does not equal realized length or isolate generation burden.

Separating temporal content changes Brier by $+.0272$ [$-.0052,+.0595$] for GPT-OSS and $+.0127$ [$-.0085,+.0434$] for Qwen3. Qwen3's rationale-first versus rationale-later contrast has 20 pairs: $\Delta$Brier $=-.0751$ [$-.1334,-.0125$] and $\Delta$accuracy $=+16.73$ [5.76,27.70] points. GPT-OSS has 11 order pairs. Qwen2.5's four arms have 1/7/8/16 valid outputs; its five-pair order interval is degenerate and unsuitable for inference. Neutral extra content also changes task burden, so these are exploratory output controls rather than a complete causal separation of schema, content, or length.

\subsection{Evidence, Representation, and Reasoning Controls}

Evidence, representation, and decoding controls contain 9,278 planned responses, all saved: 3,226 GPT-OSS (3,212 full-schema responses), 2,926 Qwen2.5 (2,915), and 3,126 Qwen3 (3,005). None is truncated; 114 of Qwen3's 121 invalid responses fail the temporal-anchor format. Standard controls request both explicit $P(\yes)$ and selected-answer probability. The probability fields are validated separately from the emitted answer. Conditions cover question-only input, removal of articles or rationale, reference-class framing, field order, confidence wording, FRS/date fields, generation settings, and V4/V8 context perturbations.

Removing articles retains description and criteria and worsens Brier in all three models (99/100/100 pairs; 32/29/41 answer flips). Rationale removal gives GPT-OSS $+.0047$ [$-.0121,+.0212$], Qwen2.5 $+.0180$ [$-.0133,+.0510$], and Qwen3 $-.0155$ [$-.0299,-.0040$]. Reference-class wording supplies no external numerical prevalence; its Brier intervals include zero for all models. Pure requested-order changes give $-.0031$ [$-.0210,+.0137$], $+.0138$ [$-.0257,+.0537$], and $-.0231$ [$-.0518,+.0057$], with 8/14/13 answer flips. Selected-answer wording versus ambiguous wording changes conditionally mapped $P(\yes)$ by $-.62$ [$-4.01,+2.84$], $-1.84$ [$-3.76,-.31$], and $+2.85$ [.70,5.16] points, with 6/96, 2/92, and 3/100 answer flips. The comparison measures responses to different confidence instructions.

Qwen3 thinking on versus off uses matched 8,192-token limits, yielding $\Delta$Brier $=-.0497$ [$-.0814,-.0187$] over 100 pairs. GPT-OSS medium/high effort versus low at the same limit gives $-.0045$ [$-.0233,+.0135$] and $-.0040$ [$-.0244,+.0170$], with 98/99 pairs. These exploratory results describe changed generation configurations, not effects attributable solely to an explanation field.

\paragraph{Qwen3 paired reasoning-mode comparison.}
The 255-question panel contains 90 Yes and 165 No outcomes, sampled by outcome and article count. Qwen3-32B-AWQ uses 4-bit weights and an FP8 attention cache on an NVIDIA L4 with vLLM 0.11.2, a 16,384-token context, and an 8,192-token generation cap. Both modes use $T=.6$, top-$p=.95$, top-$k=20$, and per-question seeds derived from base seed 42. There is one generation per condition. For the aggregate thinking contrast, we average common-valid prompt differences within question and weight questions equally. For a prompt interaction, we subtract its thinking-off difference from V0 from its thinking-on difference from V0. Each interval uses 10,000 question-bootstrap draws.

Thinking changes 181 of the 1,757 jointly valid emitted answers. The V8 schema sensitivity accepts a nonempty list of nonempty strings for temporal anchors and retains the original label and probability checks. The relaxed paired estimate is $\Delta\mathrm{Brier}=-0.0478$ [$-0.0712,-0.0250$].

\paragraph{Held-out calibration.}
On the 228 neutral-prompt questions valid under both modes, isotonic calibration reduces thinking-off Brier from .1819 to .1740 and increases thinking-on Brier from .1457 to .1494. Each prediction is calibrated using that mode's original probabilities and outcomes from the other four question folds.

An alternative FRS construction uses Qwen2.5 for 94 questions; six questions without articles require no model call. Of 100 records, 99 are valid; question 6948 is excluded rather than replaced with the original summary. Consistently formatted summary pairs hold articles, order, credibility, and question inputs fixed, omitting generator-identifying information in both conditions. All V0/V4/V8 alternative-generator Brier intervals include zero; Qwen3 V8 retains only 75 pairs. Removing FRS from V8 worsens Qwen2.5 by .0568 [.0183,.0985] and Qwen3 by .0379 [.0008,.0765]. Removing only publication-date fields improves Qwen2.5 V4 by .0292 [.0089,.0537], while dates embedded in summaries and criteria remain. Neither manipulation isolates all temporal information.

In the 30-question subset, sentence masking follows lexical overlap with a previously generated GPT-OSS V0 rationale, which is withheld from the forecast prompt. V8 Brier changes by $+.0453$ [.0223,.0733] for GPT-OSS, $+.0211$ [.0002,.0540] for Qwen2.5 (27 pairs each), and $-.0086$ [$-.0178,+.0006$] for Qwen3 (23). Synthetic contradictory evidence, actor/date substitutions, and added criterion conditions are sensitivity probes. Changed actor/date/criteria have no established new outcome and are not scored against the original label. These changes cannot validate causal faithfulness.

\paragraph{Model-assisted evidence and semantic screens.}
LLM screening provisionally identifies 272 of 3,387 articles across 204 questions as reporting relevant outcomes; 251 articles are unknown and 16 uncertain. No independent human validation is complete. The 1,108 questions with articles and no flagged outcome report still has convention-dependent GPT-OSS V4 Brier changes: $+.0105$ [.0055,.0156] under selected-answer confidence, versus $-.0248$ [$-.0299,-.0198$] under direct $P(\yes)$, averaging six temperatures. Filtering model flags does not establish unknown-outcome chronology. The enriched 100-rationale semantic screen has 42 strictly valid records and 58 unknown; all 39 definite stances match emitted answers, but 35 of 42 grounding labels are insufficient. These are provisional model labels, not human annotations or population prevalence estimates.

\subsection{Criterion-Deadline Evidence Cutoff}

Thirty diagnostic questions have criteria-based deadlines; a deadline-minus-30-day rule retains 31 articles for 16 questions, with 14 retaining none. Unknown article timezones are bounded by the declared $\pm24$-hour interval. Requiring explicit timezones retains no articles. All nine explicit-probability prompts are compared at $T=0$ on the article-bearing subset, with 144 requests per model and 27 separate planned pilots. Main responses satisfying the full schema total 143 GPT-OSS, 144 Qwen2.5, and 126 Qwen3, or 413 of 432. Paired intervals are exploratory and stratum-weighted, using 10,000 question bootstrap draws, seed 42, without multiplicity adjustment. Their small cohorts and missing strata constrain generalization. This is a publication-timestamp sensitivity; it does not establish that an outcome or model knowledge was unavailable.

\subsection{Matched-Input LLM Judge Comparison}

The GPT-OSS-120B LLM judge evaluates 100 fixed forecast records from 95 questions. The sample covers 18 groups defined by model, prompt, and presence of literal uncertainty language. Both arms receive the same question, criteria, main-study forecast answer, raw confidence, and fixed evidence excerpts; only the forecast rationale's presence varies. The judge is told that the main-study confidence field has no explicit probability definition. All summaries, FRS, and non-text evidence fields are retained; each article contributes its first 2,000 verbatim characters, with offsets and an omission notice. Truncation is selected without looking at the rationale and applied identically across arms. Missing support potentially contained in omitted text is unknown; zero requires an assessable visible defect.

The judge emits $P(\text{original answer correct})$, equal to $P(\yes)$ for a recorded Yes answer and $P(\no)$ for a recorded No answer. Resolution labels are used for scoring only after the judge responds. Validation checks the model identity, a finish reason of \texttt{stop}, the output schema, and cited evidence support. All 200 main calls completed; 71 rationale-present and 79 rationale-absent responses passed probability/quality validation. Main invalidities comprise 24 assessments using a prohibited basis for judgment, 19 responses assigning rationale ratings when no rationale is supplied, two incorrectly formatted evidence quotations, four malformed JSON responses, and one out-of-range value. No invalid response was selectively retried. The LLM generates rationale-quality ratings; scripts check format and quoted support, retaining unassessable ratings as unknown without replacement scores.

There are 59 complete pairs across 58 question IDs, with 50 correct original answers and nine errors. Results are unweighted descriptions of this enriched valid cohort. Paired question-cluster bootstrap intervals use 10,000 draws, seed 42; one draw lacks both classes and has undefined AUROC. Adding the rationale changes mean $P(\text{correct})$ by .0012 [$-.0403,+.0408$]. Brier is .1822 with and .1591 without rationale, a difference of $+.0231$ [$-.0144,+.0637$]. AUROC is .7800 and .8689, a difference of $-.0889$ [$-.2222,+.0227$]. These intervals establish neither improvement nor deterioration. Overall quality ratings increase by .3051 on the 0/.5/1 scale, without an established discrimination gain.

Among 71 valid rationale-present responses, evidence-use, criterion-application, and probability-justification ratings are unknown in 48, 27, and 32 cases. Checks of evidence support and the assessment basis account for 29, 18, and eight of these unknowns. All rationale ratings are null in valid rationale-absent responses. Two preliminary trials using full article text and two using fixed excerpts are recorded separately and excluded from the main analysis. This measures the rationale's added information about correctness under identical excerpts, using a different rubric from Gemma/Kimi.

\paragraph{Observed serialization order.}
In the evidence and decoding controls, V0 places the rationale after answer and probability in all 99 valid GPT-OSS, 100 Qwen2.5, and 100 Qwen3 responses. The field-order condition places it before both in all 99, 100, and 100 valid responses, respectively. For the 20-question temporal controls, all 20 JSON-readable outputs per model follow the requested sequence in both arms. Full-schema rationale-later/rationale-first response counts are 19/12, 8/16, and 20/20; paired intersections are used for scores. These records verify emitted field order, not internal reasoning order.

\begin{table}[!htb]
\centering\small
\setlength{\tabcolsep}{3pt}
\begin{tabular}{@{}lrrr@{}}
\toprule
Component & Saved & Schema-valid & Invalid \\
\midrule
Forecast controls & 9,278 & 9,132 & 146 \\
Prompt/output controls & 5,340 & 5,129 & 211 \\
Deadline forecasts & 432 & 413 & 19 \\
Forecast total & 15,050 & 14,674 & 376 \\
Judge main responses & 200 & 150 & 50 \\
\bottomrule
\end{tabular}
\caption{Coverage for the supplementary controls and the 100-question direct-probability sample. Schema validity also covers synthetic inputs with unknown outcomes; their Brier scores are undefined. The 150 valid judge responses yield 59 complete pairs. The counts cover distinct calls, excluding separate pilots and 2,100 reused repeat records.}
\label{tab:followup-coverage}
\end{table}

\paragraph{Generation and parsing settings.}
The controls in Table~\ref{tab:followup-coverage} use greedy Qwen decoding at $T=0$; repeat conditions use $T=.75$, top-$p=1$, and requested seeds 42--46. The default completion limit is 2,048 tokens, and the 100-question reasoning controls use 8,192. The GPT-OSS judge uses $T=0$, low reasoning effort, a 1,536-token cap, and requested seed 42. Strict scoring requires the specified fields and numeric probabilities. The shared panel has 11,475 separate scheduled responses across its five model--reasoning settings; it uses the settings reported in the main text.

\subsection{Qwen2.5 on the Shared Panel}
\label{sec:qwen25-panel}

Qwen2.5-7B-Instruct uses Qwen's Q4\_K\_M GGUF checkpoint with llama.cpp build 13560, an FP16 attention cache on one NVIDIA T4, $T=0$, a 16,384-token context limit, and at most 2,048 new tokens. It sees the same evidence for the 255 questions as Qwen3, with one greedy generation for each of the nine explicit-$P(\yes)$ prompts. Strict parsing accepts 2,289 of 2,295 responses. The paired bootstrap uses 10,000 question draws and weights by outcome and article-count strata in the full benchmark. Intervals are pointwise.

\begin{table}[!htb]
\centering\small
\setlength{\tabcolsep}{2.25pt}
\begin{tabular}{@{}lrrrr@{}}
\toprule
Prompt & Valid & Brier & Acc. (\%) & $\Delta$ Brier [95\% CI] \\
\midrule
V0 & 254 & 0.2913 & 73.6 & -- \\
V1 & 254 & 0.2341 & 72.4 & $-.0568$ [$-.0911,-.0234$] \\
V2 & 254 & 0.2385 & 70.1 & $-.0524$ [$-.0910,-.0149$] \\
V3 & 255 & 0.2259 & 71.4 & $-.0644$ [$-.0984,-.0314$] \\
V4 & 253 & 0.2568 & 70.8 & $-.0328$ [$-.0650,-.0016$] \\
V5 & 255 & 0.2378 & 70.2 & $-.0525$ [$-.0894,-.0164$] \\
V6 & 254 & 0.2233 & 72.4 & $-.0676$ [$-.1030,-.0338$] \\
V7 & 255 & 0.2236 & 70.2 & $-.0664$ [$-.1003,-.0330$] \\
V8 & 255 & 0.2244 & 73.3 & $-.0657$ [$-.0979,-.0343$] \\
\bottomrule
\end{tabular}
\caption{Qwen2.5 results on 255 questions. Absolute scores use each prompt's strict valid set. Differences use common valid pairs versus V0. Accuracy scores emitted labels.}
\label{tab:qwen25-panel}
\end{table}

Assigning $P(\yes)=.5$ to invalid responses gives Brier .2912 for V0 and .2234 for V6. The thresholded probability disagrees with the emitted label in 36 of 254 valid V0 outputs and 4 of 254 valid V6 outputs. The unweighted V6-minus-V0 Brier difference is $-.0680$ across all 254 common valid pairs and $+.0112$ in the 218 pairs where each probability agrees with its own label. The latter is a post hoc comparison conditioned on model outputs.

\subsection{GPT-OSS on the Shared Panel}
\label{sec:gptoss-panel}

GPT-OSS-120B on Vertex AI receives the same frozen evidence as the other shared-panel runs. Each of the nine prompts has one generation per question at $T=0$, with low reasoning effort and a 2,048-token cap including reasoning. Strict parsing accepts 2,142 of 2,295 responses. Paired estimates use common valid responses and 10,000 question bootstrap draws weighted by outcome and article-count strata in the full benchmark. Intervals are pointwise.

\begin{table}[!htb]
\centering\small
\setlength{\tabcolsep}{2.25pt}
\begin{tabular}{@{}lrrrr@{}}
\toprule
Prompt & Valid & Brier & Acc. (\%) & $\Delta$ Brier [95\% CI] \\
\midrule
V0 & 248 & 0.1390 & 81.5 & -- \\
V1 & 181 & 0.1562 & 77.9 & $+.0051$ [$-.0114,+.0214$] \\
V2 & 242 & 0.1443 & 79.8 & $+.0030$ [$-.0065,+.0130$] \\
V3 & 242 & 0.1366 & 82.2 & $-.0059$ [$-.0186,+.0070$] \\
V4 & 252 & 0.1386 & 81.0 & $+.0022$ [$-.0094,+.0141$] \\
V5 & 248 & 0.1409 & 81.5 & $+.0013$ [$-.0096,+.0122$] \\
V6 & 230 & 0.1459 & 81.7 & $+.0050$ [$-.0078,+.0189$] \\
V7 & 253 & 0.1350 & 83.0 & $-.0026$ [$-.0140,+.0087$] \\
V8 & 246 & 0.1380 & 81.3 & $-.0022$ [$-.0128,+.0080$] \\
\bottomrule
\end{tabular}
\caption{Low-effort GPT-OSS-120B results on 255 questions. Absolute scores use each prompt's strict valid set. Differences use common valid pairs versus V0. Accuracy scores emitted labels.}
\label{tab:gptoss-panel}
\end{table}

Assigning $P(\yes)=.5$ to invalid responses gives Brier .1421 for V0, .1359 for V7, and .1834 for V1. The V1 paired interval uses 178 common valid questions.

The high-effort run holds the endpoint, prompts, study cases, temperature, and 2,048-token cap fixed. The strict parser accepts 1,922 of 2,295 responses. 0 of eight pointwise intervals for structured prompts versus V0 lie below zero at high effort. For the effort contrast, we average common-valid prompt pairs within each question and bootstrap questions with the same outcome and evidence-count weights.

\begin{table}[!htb]
\centering\small
\setlength{\tabcolsep}{2.8pt}
\begin{tabular}{@{}lrrr@{}}
\toprule
Prompt & Valid & Brier & Paired high $-$ low [95\% CI] \\
\midrule
V0 & 247 & 0.1168 & $-.0165$ [$-.0305,-.0026$] \\
V1 & 51 & 0.1415 & $+.0123$ [$-.0490,+.0845$] \\
V2 & 243 & 0.1238 & $-.0155$ [$-.0306,+.0001$] \\
V3 & 230 & 0.1185 & $-.0089$ [$-.0256,+.0075$] \\
V4 & 242 & 0.1164 & $-.0171$ [$-.0312,-.0033$] \\
V5 & 213 & 0.1161 & $-.0091$ [$-.0233,+.0049$] \\
V6 & 233 & 0.1201 & $-.0179$ [$-.0343,-.0000$] \\
V7 & 238 & 0.1276 & $-.0019$ [$-.0142,+.0112$] \\
V8 & 225 & 0.1085 & $-.0169$ [$-.0301,-.0042$] \\
\bottomrule
\end{tabular}
\caption{GPT-OSS-120B high effort on 255 questions. Absolute Brier scores use strict valid outputs. Differences compare effort on matched valid outputs for the same prompt.}
\label{tab:gptoss-effort}
\end{table}

\section{Reproducibility and Prompt Details}
\label{sec:reproducibility-details}

\paragraph{Dataset provenance.}
The archive omits collection times, the source API version, and whether \texttt{resolve\_time} was scheduled or actual. We assume UTC for 3,344 timezone-free timestamps. Another 35 specify a zone. Unrecorded source timezones limit precedence checks. Lead cutoffs exclude eight undated Stooq records and use resolution for 1,395 questions or an earlier named-year end for 185. Timestamp checks accompany the artifact.

\paragraph{FRS construction and use.}
Retrieval optionally uses \texttt{trafilatura} for full text and scores credibility with \texttt{heuristic\_v1}. Metadata identify GPT-OSS condition extraction for 2,793 articles. Of 594 articles without extraction metadata, 515 have conditions, 44 have empty lists, and 35 lack the field. Frozen FRS inputs are available. Some assembly prompts and timestamps are missing.

\paragraph{Model provenance.}
The full sweep uses \texttt{Qwen/Qwen2.5-7B-Instruct} and \texttt{Qwen/Qwen3-32B} with tokenizer templates, CUDA \texttt{float16}, and automatic device mapping. Qwen3 thinking is disabled. Hosted \texttt{openai/gpt-oss-120b} records identify the model and request settings. The server revision, chat template, and quantization are unknown. Shared-panel settings differ as reported. Logs preserve identifiers, inference times, prompt hashes, output counts, and errors.

\paragraph{Generation and parsing.}
Confidence below .5 occurs in 8,618 GPT-OSS, 8,045 Qwen3, and one Qwen2.5 output. The schema accepts them. Accuracy uses the emitted label, which differs from the modal answer under Eq.~\eqref{eq:probability} in these cases. The parser coerces recoverable numeric strings. GPT-OSS V0 at $T=0$ records six attempts against the three-attempt default. The nine-prompt 30-day comparison uses $T=0$.

\paragraph{Statistics.}
\texttt{paired\_\allowbreak uncertainty\_\allowbreak analysis.py} uses 10,000 bootstrap draws and 10,000 sign flips with seed 42. The manifest (\texttt{revision/manifest.json}) records commands, model identifiers, versions, input/output SHA-256 hashes, and times. Log loss clips probabilities to $[10^{-15},1-10^{-15}]$. Sign flips use the absolute mean paired difference and $p=(b+1)/(10{,}000+1)$ under sign exchangeability, where $b$ counts at least as extreme permuted statistics \citep{phipson2010permutation}.

The 30-day analysis uses the same resampling and seed, with BH correction over 24 model--variant tests per metric, probability reading, and cohort (all valid pairs or pairs with dated articles). Table~\ref{tab:signed-changes} and the extended paired tables average six matched temperatures within question, then eight variants for model summaries. Their 95\% question-bootstrap intervals condition on observed generations and have no further multiplicity adjustment. Class rates in Table~\ref{tab:variant-aggregate} pool 27 $T=0$ runs after checking input hashes and matching archived accuracies. See \texttt{revision/class\_accuracy\_t0.csv} for counts. The artifact includes analyses by baseline correctness.

\paragraph{Confidence and discrimination checks.}
Requiring $c\geq.5$ in both conditions at all six temperatures retains 848--963 GPT-OSS, 1,573--1,580 Qwen2.5, and 1,024--1,147 Qwen3 questions per variant. Mean Brier differences across eight variants stay positive under Eq.~\eqref{eq:probability} and negative under direct $P(\yes)$. The paired readings give $+.0023/-.0045$, $+.0091/-.0093$, and $+.0039/-.0182$ for GPT-OSS, Qwen2.5, and Qwen3, respectively. AUROC at $T=0$ is also mapping-sensitive. Table~\ref{tab:stored-calibration} reports cross-fitted recalibration.

\paragraph{Forecast counts and coverage.}
Table~\ref{tab:forecast-coverage} excludes FRS-removal and cutoff runs and counts each forecast once. Qwen3 V7 at $T=2$ has 22 failures and conditional Brier .0106 below the coverage-aware score.

\begin{table}[!htb]
\centering\small
\setlength{\tabcolsep}{3pt}
\begin{tabular}{@{}lrrrr@{}}
\toprule
\textbf{Component} & \textbf{Conditions} & \textbf{Expected} & \textbf{Valid} & \textbf{Failed} \\
\midrule
Main experiment & 162 & 255,960 & 255,896 & 64 \\
Extra prompts & 15 & 23,700 & 23,686 & 14 \\
Combined total & 177 & 279,660 & 279,582 & 78 \\
\bottomrule
\end{tabular}
\caption{Forecast coverage. Each condition is one model--prompt--temperature combination. Extra prompts are outside the balanced V0--V8 experiment.}
\label{tab:forecast-coverage}
\end{table}

\paragraph{Prompt provenance.}
Recovered templates match available hashes. Qwen2.5 $T=0$ V0--V2 lack metadata. GPT-OSS $T=.25$ V0 metadata describe a later 40-row pilot whose system hash differs from the 1,580-row run. Excluding 16 pairs that use these V0 cells leaves 128. With original 144-family $q$-values, there is one Brier gain and 65 losses under Eq.~\eqref{eq:probability}, and five accuracy gains and 42 losses (\texttt{revision/provenance\_sensitivity.json}).

\subsection{Prompt Formats}
\label{sec:prompt-text}

The system requests a two-to-four-sentence rationale and prohibits unsupported information. V0, V4, and V7 use \texttt{predicted\_answer}, \texttt{confidence}, and \texttt{rationale}. The six remaining prompts add the field in Table~\ref{tab:variants}. Conditions, numbered steps, and temporal anchors are single strings. Explicit-probability runs replace \texttt{confidence} with numeric \texttt{p\_yes}, the probability of Yes regardless of the emitted label.

\paragraph{Auxiliary control instructions.}
With the same record layout, auxiliary V10 requests length-matched neutral detail, V11 generic detail, V12 irrelevant structure, and V13 rationale-first output. These supplement the 162-condition sweep.

\paragraph{Judge configuration.}
Gemma ($T=0$, 5,000 tokens) and Kimi ($T=1$, 20,000 tokens) allow five retries. Judges see the question, evidence, and forecast outputs with outcomes withheld. Human ratings are blinded to correctness and judge scores. Evidence consistency, hallucination avoidance, and usefulness map to judge source consistency, non-hallucination, and informativeness. Criterion alignment and probability support lack corresponding judge fields.

Cohen\textquotesingle s $\kappa$ thresholds scores at $\geq.5$. Spearman keeps all three levels. Seed-42 sampling with both judge scores targets 50 correct and 50 incorrect records and yields 49 and 51. The one-case difference is unexplained. Agreement describes this error-enriched cohort.

\end{document}